\documentclass[11pt]{article}

\newif\ifreview\reviewfalse  
\ifreview\usepackage[review]{acl}\else\usepackage[preprint]{acl}\fi
\usepackage{times}
\usepackage{latexsym}
\usepackage[T1]{fontenc}
\usepackage[utf8]{inputenc}
\usepackage{microtype}
\usepackage{inconsolata}
\usepackage{graphicx}
\usepackage{booktabs}
\usepackage{amsmath}
\usepackage{amssymb}
\usepackage{bm}
\usepackage{multirow}
\usepackage{xcolor}
\usepackage{colortbl}
\usepackage{xspace}
\usepackage{algorithm}
\usepackage{algorithmic}
\usepackage{tikz}
\usetikzlibrary{arrows.meta,positioning,calc,decorations.pathreplacing}


\definecolor{oiblue}{HTML}{0072B2}
\definecolor{oired}{HTML}{D55E00}
\definecolor{oigreen}{HTML}{009E73}

\newcommand{\method}{FitKV\xspace}
\newcommand{\methodfixed}{FitKV (fixed~$B$)\xspace}
\newcommand{\ours}[1]{\cellcolor{oiblue!10}{#1}}
\newcommand{\Bin}{B_{x}}          
\newcommand{\late}{\mathcal{S}}   
\newcommand{\win}{\mathcal{W}}    
\newcommand{\blk}{\mathcal{C}}    

\title{FitKV: Fitting the KV Cache Budget to Each Input\\for Long Context Inference}

\author{Paul Trust \\
  \texttt{trustpaul1000@gmail.com}}  

\begin{document}
\maketitle

\begin{abstract}
The key value (KV) cache of a large language model (LLM) dominates memory in long context inference.
Eviction methods shrink it by keeping the same number of tokens for every input, although how much an input needs varies widely.
We ask whether this budget can be set per input without training, and propose \method, which reads how strongly the final prompt queries agree on where to attend and sets a budget between a user given minimum and the full prompt.
On ten long context datasets, from NarrativeQA and HotpotQA to TREC and PassageRetrieval, \method improves on the best fixed budget baseline in ten of twelve settings, and with a minimum of 128 tokens it stays within 0.6 points of the full cache on question answering with Qwen2.5 models, where the best baseline loses 4 to 7 points.
The budgets that \method assigned show why: it keeps 65 to 87\% of the prompt, and a fixed budget of 2{,}048 tokens comes within 0.5 points of its accuracy, so the gain reflects a larger cache and not a better allocation.
The agreement signal varies little between inputs and does not track the cache that an input needs.
\ifreview\else Code is available at \url{https://github.com/paultrust26/FitKV}.\fi
\end{abstract}

\section{Introduction}
\label{sec:intro}

Large language models (LLMs) are increasingly used to read long inputs, such as reports, codebases, dialogue histories and collections of retrieved passages.
While generating, every layer of the model stores a key and a value vector for each input token, and every new token reads this key value (KV) cache in full.
For Qwen2.5-7B, the KV cache of a single 128K token input occupies 7\,GiB in 16 bit precision, half the size of the model weights, so the cache rather than the computation limits how many requests can be served at once and how fast tokens are generated.

KV cache eviction reduces this cost by keeping only part of the cache once the prompt has been processed.
The prevailing approach scores each cached token by the attention it receives and keeps the highest scoring tokens within a budget: H2O \citep{h2o} accumulates attention over all prompt positions, SnapKV \citep{snapkv} uses a window of queries at the end of the prompt, and PyramidKV \citep{pyramidkv} and Ada-KV \citep{adakv} redistribute the budget across layers and attention heads.
In all of these methods, the total budget is the same for every input.

\begin{figure}[t]
\centering
\includegraphics[width=\columnwidth]{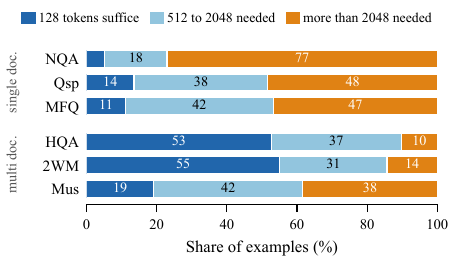}
\caption{How much cache does an example need? For each example of the six question answering tasks whose full cache score is above zero (1{,}487 of 2{,}748 examples; the full cache scores zero on 11 to 83\% of the examples of a task), we find the smallest of the budgets 128, 512 and 2{,}048 at which SnapKV reproduces the full cache score, pooled over Qwen2.5-3B and Qwen2.5-7B. In the single document tasks, 5 to 14\% of examples need only 128 tokens while 47 to 77\% need more than 2{,}048.}
\label{fig:need}
\end{figure}

Inputs, however, differ widely in how much of their context they use.
A question answered by a single sentence needs very little of its context, while a question whose evidence is spread over a long input needs much more, and both kinds occur within the same task.
In the six question answering tasks we study, on the examples for which the full cache scores above zero, SnapKV with a budget of 128 tokens reproduces the full cache score for 29\% of the examples, whereas for 36\% even 2{,}048 tokens are not enough (Figure~\ref{fig:need}).
A fixed budget is therefore too large for some inputs and too small for many, and no single value serves both.
The difficulty is to tell the two kinds of input apart before generating, without labels and without an extra pass through the model.

\begin{figure*}[t]
\centering
\resizebox{\textwidth}{!}{%
\begin{tikzpicture}[font=\footnotesize, >={Stealth[length=4.5pt]}, line width=0.55pt,
  box/.style={draw, rounded corners=2pt, align=center, inner sep=4pt, minimum height=1.05cm},
  lbl/.style={font=\footnotesize\bfseries},
  flow/.style={->, line width=0.7pt}]

  \node[lbl] at (0.7,3.3) {(a) Prefill};
  \node[lbl] at (3.9,3.3) {(b) Window attention};
  \node[lbl] at (7.45,3.3) {(c) Disagreement};
  \node[lbl] at (10.85,3.3) {(d) Routing};
  \node[lbl] at (14.2,3.3) {(e) Per input budget};

  \foreach \i in {0,...,5}
    \draw[fill=gray!12, draw=gray!60] (0,{1.0+\i*0.22}) rectangle (1.4,{1.0+\i*0.22+0.16});
  \foreach \i in {6,7,8}
    \draw[fill=oiblue!22, draw=oiblue!80] (0,{1.0+\i*0.22}) rectangle (1.4,{1.0+\i*0.22+0.16});
  \draw[decorate, decoration={brace, amplitude=3pt}] (-0.08,2.32) -- (-0.08,2.92)
    node[midway, left=4pt] {$\late$};
  \node[align=center] at (0.7,0.6) {$L$ layers,\\$n$ tokens};

  \begin{scope}[shift={(2.7,1.4)}]
    \foreach \row [count=\r] in {
      {8,55,6,4,30,5,4,70,6,9,5,18},
      {6,10,5,4,60,5,6,20,5,8,40,6},
      {50,8,6,5,12,5,4,65,6,5,6,10},
      {6,8,45,5,10,6,5,15,55,6,5,8},
      {10,60,6,5,8,5,30,12,6,5,6,50},
      {6,8,6,40,9,5,5,70,6,25,5,8}} {
      \foreach \v [count=\c] in \row
        \fill[oiblue!\v] ({(\c-1)*0.2},{(6-\r)*0.2}) rectangle ({\c*0.2},{(7-\r)*0.2});
    }
    \draw[gray!70] (0,0) grid[step=0.2] (2.4,1.2);
    \draw (0,0) rectangle (2.4,1.2);
  \end{scope}
  \node at (3.9,2.88) {$A^{(\ell)}_{t,j}$ for $\ell\in\late$};
  \node[align=center] at (3.9,0.95) {rows: queries $t\in\win$\\columns: blocks $j$};

  \node[box, fill=oiblue!6] (disp) at (7.45,2.0)
    {per block over queries:\\mean $\mu^{(\ell)}_j$, std.\ $\sigma^{(\ell)}_j$\\[3pt]
     $D_\ell=\hat\sigma^{(\ell)}/\hat\mu^{(\ell)}$};

  \node[box, fill=oiblue!6] (lam) at (10.85,2.0)
    {$\bar D=\tfrac{1}{|\late|}\textstyle\sum_{\ell\in\late}D_\ell$\\[4pt]
     $\lambda=\min(1,\bar D/2)$};

  \draw[line width=2.4pt, gray!30] (12.75,2.0) -- (15.65,2.0);
  \draw[line width=2.4pt, oiblue] (12.75,2.0) -- (14.75,2.0);
  \draw (12.75,1.86) -- (12.75,2.14) node[above] {$B$};
  \draw (15.65,1.86) -- (15.65,2.14) node[above] {$n$};
  \fill[oiblue] (14.75,2.0) circle (2.6pt);
  \node[above=3pt, text=oiblue] at (14.75,2.0) {$\Bin$};
  \node at (14.2,1.5) {$\Bin=\lfloor n-\lambda(n-B)\rfloor$};
  \node[text=gray, font=\scriptsize] at (14.2,1.12) {agreement keeps $\Bin$ near $n$};

  \draw[flow] (1.55,2.0) -- (2.6,2.0);
  \draw[flow] (5.2,2.0) -- (disp.west);
  \draw[flow] (disp.east) -- (lam.west);
  \draw[flow] (lam.east) -- (12.6,2.0);

  \node[lbl] at (7.45,-0.25) {(f) Block selection, every layer};
  \node[box, fill=oigreen!8, minimum height=0.8cm] (score) at (7.45,-1.0)
    {$s^{(\ell)}_j=\mu^{(\ell)}_j+\lambda_\ell\,\sigma^{(\ell)}_j+\eta\,\tilde g^{(\ell)}_j$};
  \foreach \i in {1,2,5,7,8}
    \draw[fill=oiblue!55, draw=oiblue] ({12.75+(\i-1)*0.3},-1.15) rectangle ({12.75+(\i-1)*0.3+0.24},-0.85);
  \foreach \i in {3,4,6,9}
    \draw[fill=white, draw=gray!60, dashed] ({12.75+(\i-1)*0.3},-1.15) rectangle ({12.75+(\i-1)*0.3+0.24},-0.85);
  \draw[fill=oiblue!30, draw=oiblue] (15.5,-1.15) rectangle (16.0,-0.85);
  \node[anchor=west] at (16.02,-1.0) {$\win$};
  \node[anchor=west] at (12.7,-1.42) {keep the top $K$ blocks, window included};

  \draw[flow] (disp.south) -- (7.45,-0.05);
  \draw[flow] (score.east) -- (12.6,-1.0);
  \draw[flow, oiblue] (14.75,0.9) -- (14.75,-0.75);
  \node[anchor=west, text=oiblue] at (14.8,-0.15) {$K=\lfloor\Bin/P\rfloor$};
\end{tikzpicture}%
}
\caption{Overview of \method. (a) After the prompt pass over $n$ tokens, the queries and the KV cache of every layer are available; the last third of the layers forms $\late$. (b) In each late layer, the window queries $t\in\win$ attend to the context blocks $j$. (c) Each block receives a mean $\mu^{(\ell)}_j$ and a standard deviation $\sigma^{(\ell)}_j$ of attention over the queries, and their ratio $D_\ell$ measures how much the queries disagree on where to look. (d) The late layer average $\bar D$ gives the routing scalar $\lambda$. (e) $\lambda$ places the budget $\Bin$ of the input between the minimum $B$ and the full length $n$ (Eq.~\ref{eq:budget}). (f) Every layer scores its blocks with the same statistics and a value term (Eq.~\ref{eq:score}) and keeps the top $K=\lfloor\Bin/P\rfloor$ blocks, window included.}
\label{fig:overview}
\end{figure*}
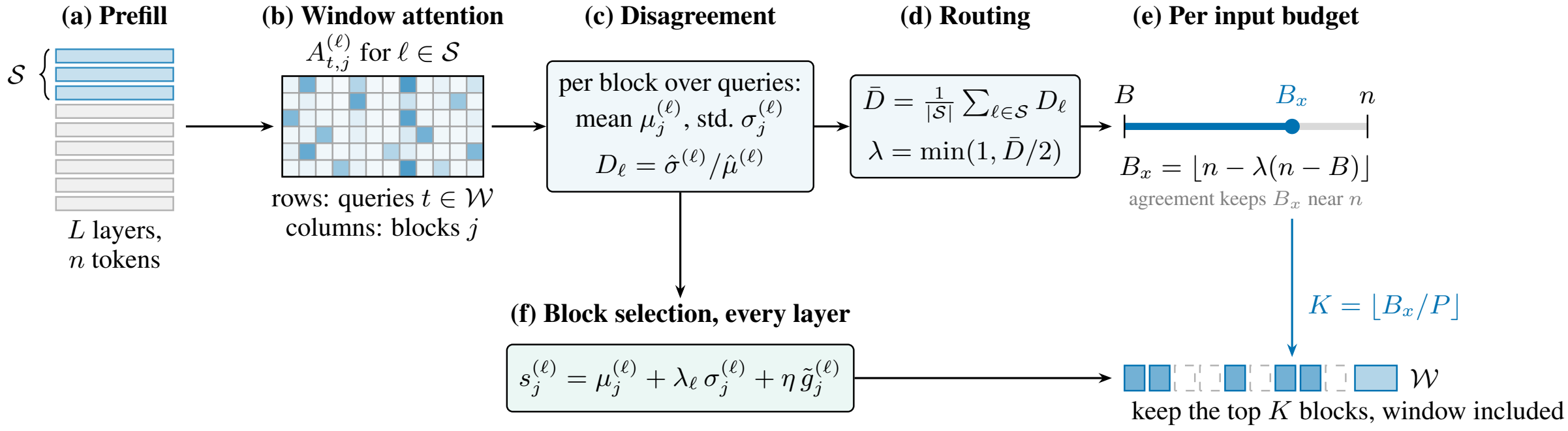

We address this with \method, which derives the budget of each input from the attention its prompt already produces.
After the prompt has been processed, \method measures how much the final prompt queries, which usually contain the question, differ in which parts of the context they read in the last third of the layers.
It maps this dispersion to a scalar between zero and one that places the budget of the input between a user given minimum and the full input length, and the same attention statistics decide which tokens are kept (Figure~\ref{fig:overview}).
We hypothesise that queries which agree on where to look indicate evidence worth preserving in full, and that queries which disagree indicate fragmented attention that tolerates a smaller cache; Section~\ref{sec:results} tests this.
The method needs no training and no extra model pass.

We evaluate \method on NarrativeQA, Qasper, MultiFieldQA, HotpotQA, 2WikiMultihopQA, MuSiQue, TREC, TriviaQA, PassageCount and PassageRetrieval, with three LLMs and eight eviction baselines.
At the same minimum budget, \method improves on the best fixed budget method in ten of twelve settings, and with a minimum of 128 tokens it stays within 0.6 points of the full cache on question answering with the Qwen2.5 models, where the best baseline loses 4 to 7 points.
The budgets that it assigned, which we logged, show however that it keeps 65 to 87\% of the prompt, and that SnapKV with 2{,}048 tokens comes within 0.5 points of its accuracy on both models; the agreement signal varies little between inputs and is weakly negatively related to the cache that an input needs.
Our contributions are an analysis showing that the cache an input needs varies widely within a task, a training free budget rule based on the dispersion of window attention, and an evaluation showing that its accuracy comes from keeping most of the prompt and not from a better allocation.

\section{Related Work}
\label{sec:related}

Reducing the KV cache after the prompt has been processed has become a standard way to make long context inference affordable, and most methods differ in how they decide which tokens matter.
H2O \citep{h2o} keeps the tokens with the largest attention accumulated over all queries, on the premise that tokens attended to often in the past remain important.
SnapKV \citep{snapkv} avoids both problems by pooling only the attention of a short observation window at the end of the prompt, which usually contains the question, and has become the standard base for later work.
Quest \citep{quest} keeps the entire cache in memory and, at each generation step, loads only the blocks of tokens whose upper bound on attention is highest, which saves memory bandwidth but not memory.
StreamingLLM \citep{streamingllm} and InfLLM \citep{infllm} target unbounded streams, keeping a few initial tokens and a recent window, or retrieving stored blocks on demand.
Common to these methods is a single budget for every input, which our method keeps as a minimum but no longer imposes as a ceiling.

A second line of work changes how a fixed budget is distributed rather than which tokens fill it.
PyramidKV \citep{pyramidkv} gives lower layers, whose attention is broad, a larger share than upper layers, whose attention is focused, and Ada-KV \citep{adakv} lets heads with concentrated attention give up capacity to heads that need it.
FastGen \citep{fastgen} chooses a compression policy for each head from the attention pattern it observes, and DynamicKV \citep{dynamickv} adjusts the number of tokens retained per layer to the task.
CakeKV \citep{cakekv} assigns each layer a share of the total according to the spatial and temporal dynamics of its attention, and DefensiveKV \citep{defensivekv} aggregates the scores of the heads so that a block that is critical to a single head is not averaged away.
Most of these methods leave the total budget of an input unchanged, and they lose accuracy when that total is small.
Our method is complementary to them: it changes the total per input, and either allocation scheme could be applied within the budget it assigns.

Attention weights alone ignore the content of the cached values; \citet{vatp} show that adding a value based term improves token selection, and our score includes a related term.
ReFreeKV \citep{refreekv} also abandons a fixed budget: it prunes tokens in order of importance until the attention norm of the remaining cache drops by more than a fixed fraction, aiming at full cache accuracy with as few tokens as possible.
Our method differs in the signal and in the guarantee: it reads the agreement among many prompt queries in the late layers rather than the attention of a single token, and it takes a minimum budget from the user, which inputs with strong disagreement receive exactly.

Like Quest, our method evicts contiguous blocks of tokens, which map directly onto the fixed size memory blocks of serving systems such as PagedAttention \citep{vllm}.

\section{Method}
\label{sec:method}

\subsection{Setting and notation}
\label{sec:notation}

A decoder has $L$ layers indexed by $\ell$, each with $H$ key value heads of dimension $d$.
For models with grouped query attention (GQA; \citealp{gqa}), we average the queries within each group, not the attention weights, so that every query corresponds to one key value head.
After processing a prompt $x$ of $n$ tokens, we hold the queries $\bm q^{(\ell,h)}_t$, taken after the rotary position embedding, and the cached keys $\bm k^{(\ell,h)}_i$ and values $\bm v^{(\ell,h)}_i$ of every layer $\ell$ and head $h$.
We group the cache into blocks of $P$ consecutive tokens, the unit of eviction.
Let $\win$ be the last $w$ positions of the prompt, the observation window, and let the context be the $n'=P\lfloor (n-w)/P\rfloor$ tokens before it, rounded down to whole blocks and split into $m=n'/P$ blocks $\blk_1,\dots,\blk_m$.
The last $n-n'$ tokens, which are the window and up to $P-1$ tokens before it, form the window blocks.
The user specifies a minimum budget $B$, in tokens per layer.
An eviction method keeps $\Bin$ tokens per layer for input $x$, with $B\leq\Bin\leq n$, and discards the rest before generation; fixed budget methods use $\Bin=B$ for every input.

\subsection{Query agreement}
\label{sec:agreement}

We measure agreement through the attention that the window queries pay to the blocks of the context.
For a query $t\in\win$ and a context token $i\leq n'$, the attention weight, normalised over the context only, is
\begin{equation}
  a^{(\ell,h)}_{t,i} = \frac{\exp\bigl(\bm q^{(\ell,h)\top}_t \bm k^{(\ell,h)}_i/\sqrt d\bigr)}{\sum_{i'\leq n'}\exp\bigl(\bm q^{(\ell,h)\top}_t \bm k^{(\ell,h)}_{i'}/\sqrt d\bigr)}.
  \label{eq:attn}
\end{equation}
Following SnapKV, we smooth $a^{(\ell,h)}_{t,i}$ along $i$ with a moving average of width five, giving $\tilde a^{(\ell,h)}_{t,i}$, and aggregate it to blocks and heads:
\begin{equation}
  A^{(\ell)}_{t,j} = \frac{1}{H}\sum_{h=1}^{H}\sum_{i\in\blk_j}\tilde a^{(\ell,h)}_{t,i}.
  \label{eq:blockattn}
\end{equation}
Each row $A^{(\ell)}_{t,\cdot}$ describes where query $t$ looks.
Across the window, each block $j$ thus receives a mean attention and a standard deviation,
\begin{align}
  \mu^{(\ell)}_j &= \frac1w\sum_{t\in\win} A^{(\ell)}_{t,j}, \notag\\
  \sigma^{(\ell)}_j &= \Bigl(\frac{1}{w-1}\sum_{t\in\win}\bigl(A^{(\ell)}_{t,j}-\mu^{(\ell)}_j\bigr)^2\Bigr)^{1/2}.
  \label{eq:moments}
\end{align}
A block that all window queries read to the same extent has $\sigma^{(\ell)}_j$ close to zero, whereas a block that some queries read and others ignore has a large $\sigma^{(\ell)}_j$.
We summarise a layer by its disagreement
\begin{equation}
  D_\ell = \frac{\hat\sigma^{(\ell)}}{\hat\mu^{(\ell)}+\varepsilon},
  \label{eq:disagree}
\end{equation}
where $\hat\sigma^{(\ell)}$ and $\hat\mu^{(\ell)}$ are the averages of $\sigma^{(\ell)}_j$ and $\mu^{(\ell)}_j$ over the $m$ blocks and $\varepsilon=10^{-8}$ prevents division by zero.
Because each row of $A^{(\ell)}$ sums to approximately one, $\hat\mu^{(\ell)}\approx 1/m$ and $D_\ell\approx m\,\hat\sigma^{(\ell)}$.
$D_\ell$ is not negative and at most about $\sqrt w$, which it reaches when every window query reads a different block, so it ranges from 0 to about 8 for $w=64$.
It is low when the window queries agree on where to look, whether their attention is broad or focused, and high when different queries look at different parts of the context; it therefore does not separate a broad pattern, which needs a large cache, from a focused one, which needs a small cache.

We read the signal from the late layers, whose representations are closest to the output, and average the disagreement over the last third of them,
\begin{equation}
  \bar D = \frac{1}{|\late|}\sum_{\ell\in\late} D_\ell,\qquad \late=\{\lfloor 2L/3\rfloor+1,\dots,L\}.
  \label{eq:dbar}
\end{equation}

\subsection{Input adaptive budget}
\label{sec:budget}

The averaged disagreement is mapped to the unit interval by
\begin{equation}
  \lambda = \min\bigl(1,\ \bar D/2\bigr),
  \label{eq:lambda}
\end{equation}
where the divisor 2 is a hand set constant that we did not tune and that depends on $w$.
The budget of input $x$ is then
\begin{equation}
  \Bin = \bigl\lfloor\, n-\lambda\,(n-B)\,\bigr\rfloor .
  \label{eq:budget}
\end{equation}
Equation~\eqref{eq:budget} starts from the full input and removes a fraction $\lambda$ of the tokens above the minimum: with full agreement ($\lambda=0$) the whole cache is kept, and with strong disagreement ($\lambda=1$) the cache shrinks to the minimum $B$.
For $n>B$ the budget always satisfies $B\leq\Bin\leq n$ and decreases monotonically in $\lambda$, and the full cache is kept only when $\lambda=0$, which did not occur in any logged run (Section~\ref{sec:results}).
As an example, consider an input of $n=8{,}000$ tokens with a minimum of $B=128$.
If the late layer queries agree strongly, say $\bar D=0.2$, then $\lambda=0.1$ and the input keeps $\Bin=7{,}212$ tokens, about 90\% of its cache; if they disagree, say $\bar D=1.6$, then $\lambda=0.8$ and it keeps $1{,}702$ tokens; with $\bar D\geq2$ it keeps only the minimum of 128.
The minimum $B$ thus bounds the cache of inputs with strong disagreement from below, while $\lambda$ decides how far each input stays above it.
Fixing $\lambda=1$ for every input turns \method into a fixed budget method that uses our token selection; we report this variant as \methodfixed; it differs from \method in the amount of cache kept as well as in its allocation.

\subsection{Block selection}
\label{sec:select}

Given $\Bin$, every layer keeps the $K=\lfloor\Bin/P\rfloor$ blocks with the highest scores.
The score combines three terms computed from quantities already available.
The first two are the mean and the standard deviation of Eq.~\eqref{eq:moments}, weighted by the layer's own disagreement $\lambda_\ell=\min(1,D_\ell/2)$, so that a block read by many queries, or read strongly by a few, scores highly.
The third term measures how much a block's values would change the attention output.
For head $h$, let $\alpha^{(\ell,h)}_j$ be the attention that block $j$ receives, averaged over the window, let $\bm u^{(\ell,h)}_j$ be the mean value vector of the block, and let $\bm o^{(\ell,h)}$ be the attention output averaged over the window:
\begin{align*}
  \alpha^{(\ell,h)}_j &= \frac1w\sum_{t\in\win}\sum_{i\in\blk_j}\tilde a^{(\ell,h)}_{t,i},\\
  \bm o^{(\ell,h)} &= \frac1w\sum_{t\in\win}\sum_{i\leq n'}\tilde a^{(\ell,h)}_{t,i}\,\bm v^{(\ell,h)}_i .
\end{align*}
The value term is
\begin{equation}
  g^{(\ell)}_j = \frac{1}{H}\sum_{h=1}^{H} \alpha^{(\ell,h)}_j\,\frac{\bigl\lVert \bm u^{(\ell,h)}_j-\bm o^{(\ell,h)}\bigr\rVert_2}{\sqrt d},
  \label{eq:value}
\end{equation}
which is large for blocks that are attended to and whose values differ from what the window already reads.
After rescaling $g^{(\ell)}$ to the range of the attention terms,
\begin{equation}
  \tilde g^{(\ell)}_j = g^{(\ell)}_j\cdot\frac{\max_{j'}\bigl(\mu^{(\ell)}_{j'}+\lambda_\ell\,\sigma^{(\ell)}_{j'}\bigr)}{\max_{j'} g^{(\ell)}_{j'}},
  \label{eq:rescale}
\end{equation}
the score of block $j$ in layer $\ell$ is
\begin{equation}
  s^{(\ell)}_j = \mu^{(\ell)}_j + \lambda_\ell\,\sigma^{(\ell)}_j + \eta\,\tilde g^{(\ell)}_j,
  \label{eq:score}
\end{equation}
with $\eta=0.3$.
The window blocks are always kept and count towards the $K$ blocks, so that a minimum of $B=128$ leaves room for only three or four context blocks, and all heads of a layer keep the same blocks, unlike in Ada-KV.
Algorithm~\ref{alg:method} gives the complete procedure.

\begin{algorithm}[t]
\caption{\method, applied once after the prompt}
\label{alg:method}
\small
\begin{algorithmic}[1]
\REQUIRE queries $\bm q$ and KV cache $(\bm k,\bm v)$ of a prompt with $n$ tokens; minimum budget $B$; block size $P$; window size $w$; smoothing width 5; late layers $\late$; divisor 2; value weight $\eta$
\ENSURE KV cache with $\lfloor\Bin/P\rfloor$ blocks per layer
\IF{$n\leq B$}
  \RETURN $(\bm k,\bm v)$ \COMMENT{nothing to evict}
\ENDIF
\STATE $n'\leftarrow P\lfloor (n-w)/P\rfloor$;\; $m\leftarrow n'/P$;\; the last $n-n'$ tokens are the window blocks
\FOR{$\ell=1,\dots,L$}
  \STATE $A^{(\ell)}\leftarrow$ block attention, Eqs.~\eqref{eq:attn} and \eqref{eq:blockattn}
  \STATE $\mu^{(\ell)},\sigma^{(\ell)}\leftarrow$ Eq.~\eqref{eq:moments};\; $D_\ell\leftarrow$ Eq.~\eqref{eq:disagree}
  \STATE $\lambda_\ell\leftarrow\min(1,D_\ell/2)$
\ENDFOR
\STATE $\lambda\leftarrow\min\bigl(1,\bar D/2\bigr)$ with $\bar D$ from Eq.~\eqref{eq:dbar}
\STATE $\Bin\leftarrow\lfloor n-\lambda(n-B)\rfloor$ \COMMENT{Eq.~\eqref{eq:budget}}
\IF{$\Bin=n$}
  \RETURN $(\bm k,\bm v)$ \COMMENT{only if $\lambda=0$}
\ENDIF
\STATE $K\leftarrow\lfloor\Bin/P\rfloor$
\FOR{$\ell=1,\dots,L$}
  \STATE $\tilde g^{(\ell)}\leftarrow$ Eqs.~\eqref{eq:value} and \eqref{eq:rescale}
  \STATE $s^{(\ell)}_j\leftarrow\mu^{(\ell)}_j+\lambda_\ell\sigma^{(\ell)}_j+\eta\,\tilde g^{(\ell)}_j$ for all $j$
  \STATE $s^{(\ell)}_j\leftarrow\infty$ for the blocks of the window
  \STATE keep the $K$ blocks with the largest $s^{(\ell)}_j$, the window included; evict the others
\ENDFOR
\RETURN the compressed cache
\end{algorithmic}
\end{algorithm}

Equation~\eqref{eq:attn} restricted to the window takes $O(w\,n'\,d)$ operations per head and layer, as in SnapKV, and the value term adds operations of the same order, so the cost grows linearly with the prompt length whereas processing the prompt grows quadratically.
The attention weights of the window must be materialised, which fused attention kernels avoid, and we did not measure wall clock overhead.

\section{Experimental Setup}
\label{sec:setup}

\paragraph{Models.}
We use Qwen2.5-3B and Qwen2.5-7B \citep{qwen25} and Llama-3.1-8B \citep{llama31}, and Phi-3.5-mini \citep{phi35} for the ablation of the layers.
Prompts and example sets follow LongBench \citep{longbench}, inputs are truncated to 16{,}384 tokens, and decoding is greedy.

\paragraph{Tasks and metrics.}
Our main measure is the mean token F1 over six question answering tasks, three on single documents, NarrativeQA (NQA; \citealp{narrativeqa}), Qasper (Qsp; \citealp{qasper}) and MultiFieldQA (MFQ; \citealp{longbench}), and three on multiple documents, HotpotQA (HQA; \citealp{hotpotqa}), 2WikiMultihopQA (2WM; \citealp{twowiki}) and MuSiQue (Mus; \citealp{musique}).
Where all methods have matched runs, we add TREC \citep{trec} (accuracy), TriviaQA (TQA; \citealp{triviaqa}; F1), and the synthetic tasks PassageCount (PCnt) and PassageRetrieval (PRe) of LongBench (accuracy).

\paragraph{Comparisons.}
We compare methods only on identical examples.
Grid~A covers Qwen2.5-3B and Qwen2.5-7B at $B\in\{128,512,2048\}$ on the six question answering tasks, with the full cache.
Grid~B covers $B\in\{256,1024\}$ for Qwen2.5-3B, Qwen2.5-7B and Llama-3.1-8B, and Grid~C adds CakeKV \citep{cakekv}, DefensiveKV \citep{defensivekv} and ReFreeKV \citep{refreekv} for Qwen2.5-3B and Llama-3.1-8B at $B\in\{256,1024\}$; their tasks are listed in Tables~\ref{tab:gridb} and~\ref{tab:gridc}.
The baselines are H2O, Quest, SnapKV, PyramidKV and Ada-KV, and we include \methodfixed.
All methods evict blocks of $P=16$ tokens with a window of $w=64$ queries and smoothing width five, so that they differ only in the block score and the budget.
$B$ is the per layer budget of fixed budget methods and the minimum budget of \method.

\section{Results and Discussion}
\label{sec:results}

\begin{table}[t]
\centering
\small
\resizebox{\columnwidth}{!}{\begin{tabular}{@{}l ccc ccc@{}}
\toprule
 & \multicolumn{3}{c}{Qwen2.5-3B} & \multicolumn{3}{c}{Qwen2.5-7B} \\
\cmidrule(lr){2-4}\cmidrule(l){5-7}
Method & 128 & 512 & 2048 & 128 & 512 & 2048 \\
\midrule
Full cache & \textit{26.4} & \textit{26.4} & \textit{26.4} & \textit{18.6} & \textit{18.6} & \textit{18.6} \\
\midrule
H2O & 10.6 & 13.8 & 15.9 & 10.6 & 12.2 & 14.3 \\
Quest & 11.6 & 14.5 & 16.6 & 12.3 & 14.4 & 15.9 \\
SnapKV & 18.8 & 23.6 & \textbf{26.2} & 14.3 & \underline{17.3} & 18.1 \\
PyramidKV & 17.6 & 20.0 & 24.0 & 13.5 & 15.8 & 18.0 \\
Ada-KV & \underline{19.1} & 22.3 & 26.0 & 13.9 & 15.5 & 18.4 \\
\midrule
\methodfixed & 18.8 & \underline{24.2} & 25.9 & \underline{14.4} & \underline{17.3} & \underline{18.5} \\
\method & \ours{\textbf{25.9}} & \ours{\textbf{25.9}} & \ours{\underline{26.1}} & \ours{\textbf{18.6}} & \ours{\textbf{18.6}} & \ours{\textbf{18.7}} \\
\bottomrule
\end{tabular}
}
\caption{Grid A: mean score over the six question answering tasks for budgets $B$ of 128, 512 and 2048 tokens per layer (higher is better). All rows of a column use identical examples. \textbf{Bold}: best compressed method; \underline{underline}: second best.}
\label{tab:grida}
\end{table}

\paragraph{Accuracy across budgets.}
Table~\ref{tab:grida} shows that fixed budget methods lose accuracy steadily as the budget shrinks.
At $B=128$, the best of them trails the full cache by 7.3 points on Qwen2.5-3B (Ada-KV, 19.1 against 26.4) and by 4.2 points on Qwen2.5-7B (\methodfixed, 14.4 against 18.6), and the gap closes only at $B=2048$.
H2O and Quest stay far below the other methods at every budget, since accumulated attention and single query bounds select poorly when the cache is reduced once after the prompt.
\method stays within 0.6 points of the full cache at every budget on both models, which at $B=128$ amounts to an improvement of 6.8 points on Qwen2.5-3B and 4.2 points on Qwen2.5-7B over the best fixed budget method.

\begin{table}[t]
\centering
\small
\resizebox{\ifdim\width>\columnwidth\columnwidth\else\width\fi}{!}{\begin{tabular}{@{}l r r r r r c@{}}
\toprule
Model & $B$ & $n$ & $\Bin$ & kept (\%) & 10 to 90\% & $\lambda$ \\
\midrule
Qwen2.5-3B & 128 & 9{,}113 & 6{,}103 & 67 & 61 to 74 & 0.33 \\
 & 256 & 9{,}645 & 6{,}554 & 68 & 62 to 75 & 0.33 \\
 & 512 & 9{,}645 & 6{,}639 & 70 & 62 to 76 & 0.33 \\
 & 1024 & 9{,}648 & 6{,}809 & 72 & 64 to 79 & 0.33 \\
 & 2048 & 9{,}812 & 7{,}257 & 76 & 68 to 85 & 0.33 \\
\midrule
Qwen2.5-7B & 128 & 10{,}472 & 6{,}779 & 65 & 57 to 73 & 0.36 \\
 & 256 & 9{,}993 & 6{,}662 & 67 & 58 to 75 & 0.34 \\
 & 512 & 10{,}479 & 6{,}922 & 66 & 58 to 75 & 0.36 \\
 & 1024 & 9{,}998 & 6{,}928 & 71 & 62 to 79 & 0.34 \\
 & 2048 & 10{,}565 & 7{,}529 & 73 & 64 to 83 & 0.36 \\
\midrule
Llama-3.1-8B & 256 & 9{,}415 & 8{,}014 & 86 & 82 to 89 & 0.15 \\
 & 1024 & 9{,}422 & 8{,}133 & 87 & 83 to 91 & 0.15 \\
\bottomrule
\end{tabular}
}
\caption{Cache kept by \method, from the budgets $\Bin$ logged for every example (ten task set, all examples run): mean prompt length $n$ and mean budget $\Bin$ in tokens, the mean share of the prompt that is kept, its 10th to 90th percentile range, and the mean scalar $\lambda$. $\Bin<n$ and $\Bin\geq B$ held for every example.}
\label{tab:effcache}
\end{table}

\begin{table}[t]
\centering
\small
\resizebox{\ifdim\width>\columnwidth\columnwidth\else\width\fi}{!}{\begin{tabular}{@{}l l r r@{}}
\toprule
Model & Method & Cache (tokens) & Score \\
\midrule
Qwen2.5-3B & Full cache & 10{,}479 & 26.4 \\
 & SnapKV, $B=128$ & 128 & 18.8 \\
 & SnapKV, $B=512$ & 512 & 23.6 \\
 & SnapKV, $B=2048$ & 2048 & 26.2 \\
 & \method, $B=128$ & 6{,}289 & 25.9 \\
 & \method, $B=512$ & 7{,}158 & 25.9 \\
 & \method, $B=2048$ & 7{,}730 & 26.1 \\
\midrule
Qwen2.5-7B & Full cache & 10{,}479 & 18.6 \\
 & SnapKV, $B=128$ & 128 & 14.3 \\
 & SnapKV, $B=512$ & 512 & 17.3 \\
 & SnapKV, $B=2048$ & 2048 & 18.1 \\
 & \method, $B=128$ & 6{,}779 & 18.6 \\
 & \method, $B=512$ & 6{,}922 & 18.6 \\
 & \method, $B=2048$ & 7{,}529 & 18.7 \\
\bottomrule
\end{tabular}
}
\caption{Score against the cache kept, six question answering tasks, Grid A. Cache is the fixed budget $B$ per layer for SnapKV and the mean $\Bin$ for \method (the logged examples of the six tasks; Qwen2.5-3B at $B=128$ lacks MuSiQue); the full cache keeps the whole prompt.}
\label{tab:matched}
\end{table}

\paragraph{Effective cache size.}
Table~\ref{tab:effcache} reports the budget $\Bin$ that \method assigned to each example.
\method keeps 65 to 76\% of the prompt on the Qwen models and 86 to 87\% on Llama-3.1-8B, and the minimum $B$ has little effect: raising it from 128 to 2{,}048 changes the mean cache on Qwen2.5-3B from 6{,}103 to 7{,}257 tokens.
The scalar $\lambda$ is nearly constant across inputs, with a mean of 0.33 on Qwen2.5-3B, 0.36 on Qwen2.5-7B and 0.15 on Llama-3.1-8B and a standard deviation between 0.02 and 0.06, and the budget is never at the minimum.
The scores of \method in Tables~\ref{tab:grida}, \ref{tab:gridb} and~\ref{tab:gridc} are therefore obtained with 6{,}000 to 8{,}000 tokens per layer on average, against 128 to 2{,}048 for the fixed budget methods, and comparing methods at the same minimum $B$ does not compare them at the same cache size.
Table~\ref{tab:matched} sets the accuracy against the cache kept.
On Qwen2.5-3B, SnapKV with 2{,}048 tokens scores 26.2, as much as \method with 6{,}289 tokens on average (25.9); on Qwen2.5-7B, \method scores 0.5 points more than SnapKV (18.6 against 18.1) with 3.3 times the cache.
We did not test fixed budgets above 2{,}048 tokens, so the comparison at equal cache size is incomplete, but it gives no evidence that \method places its cache better than a fixed budget does.

\paragraph{Does the signal follow the need?}
On the examples with a full cache score above zero, the Spearman correlation between $\lambda$ and the smallest tested SnapKV budget that reproduces the full cache score (Figure~\ref{fig:need}) is $-0.17$ on Qwen2.5-3B (685 examples) and $-0.13$ on Qwen2.5-7B (764 examples).
Examples that need more cache therefore receive a slightly larger $\lambda$ and a smaller budget, which is the opposite of the intended direction, and the share of the prompt that is kept varies by only about 13 points between the 10th and 90th percentile on the Qwen models.

\begin{table}[t]
\centering
\small
\resizebox{\columnwidth}{!}{\begin{tabular}{@{}l cc cc cc@{}}
\toprule
 & \multicolumn{2}{c}{Qwen2.5-3B} & \multicolumn{2}{c}{Qwen2.5-7B} & \multicolumn{2}{c}{Llama-3.1-8B} \\
\cmidrule(lr){2-3}\cmidrule(lr){4-5}\cmidrule(l){6-7}
Method & 256 & 1024 & 256 & 1024 & 256 & 1024 \\
Tasks & 10 & 7 & 5 & 7 & 8 & 8 \\
\midrule
H2O & 16.0 & 25.1 & 24.3 & 23.7 & 20.2 & 22.4 \\
Quest & 17.9 & 26.5 & 30.1 & 27.8 & 20.1 & 22.0 \\
SnapKV & 22.6 & 36.1 & \underline{42.1} & 38.4 & 24.5 & 27.4 \\
\midrule
\methodfixed & \underline{23.1} & \underline{36.4} & 42.0 & \underline{38.5} & \underline{24.7} & \underline{27.6} \\
\method & \ours{\textbf{28.8}} & \ours{\textbf{37.8}} & \ours{\textbf{51.4}} & \ours{\textbf{39.6}} & \ours{\textbf{28.6}} & \ours{\textbf{28.6}} \\
\bottomrule
\end{tabular}
}
\caption{Grid B: mean score over the tasks on which all listed methods share identical examples, for $B$ of 256 and 1024; formatting as in Table~\ref{tab:grida}. Tasks: Qwen2.5-3B, $B=256$: all six QA tasks, TREC, TQA, PCnt, PRe; $B=1024$: Qsp, MFQ, HQA, 2WM, Mus, TREC, TQA. Qwen2.5-7B, $B=256$: MFQ, TREC, TQA, PCnt, PRe; $B=1024$: NQA, MFQ, Mus, TREC, TQA, PCnt, PRe. Llama-3.1-8B, both budgets: all six QA tasks, TREC, TQA. Columns average different task sets and are not comparable with each other; no full cache run is available for Llama-3.1-8B.}
\label{tab:gridb}
\end{table}

\paragraph{Other models and tasks.}
Table~\ref{tab:gridb} covers $B\in\{256,1024\}$, Llama-3.1-8B, and few shot and synthetic tasks.
\method has the highest mean in all six settings, and its margin over the best baseline is largest at $B=256$, with 6.2 points on Qwen2.5-3B, 9.2 on Qwen2.5-7B and 4.0 on Llama-3.1-8B, shrinking to between 1.2 and 1.7 points at $B=1024$.

\begin{table}[t]
\centering
\small
\begin{tabular}{@{}l cc cc@{}}
\toprule
 & \multicolumn{2}{c}{Qwen2.5-3B} & \multicolumn{2}{c}{Llama-3.1-8B} \\
\cmidrule(lr){2-3}\cmidrule(l){4-5}
Method & 256 & 1024 & 256 & 1024 \\
Tasks & 5 & 3 & 7 & 7 \\
\midrule
H2O & 6.3 & 9.7 & 25.2 & 27.3 \\
Quest & 8.7 & 11.2 & 25.4 & 27.5 \\
SnapKV & 12.3 & 18.5 & 30.1 & 33.1 \\
CakeKV & \underline{13.0} & \underline{19.0} & 29.2 & 33.0 \\
DefensiveKV & 11.4 & 16.7 & 29.8 & 32.1 \\
ReFreeKV & 12.3 & 18.6 & 30.1 & 33.2 \\
\midrule
\methodfixed & \underline{13.0} & \textbf{19.4} & \underline{30.3} & \underline{33.6} \\
\method & \ours{\textbf{14.9}} & \ours{\underline{19.0}} & \ours{\textbf{34.3}} & \ours{\textbf{34.2}} \\
\bottomrule
\end{tabular}

\caption{Grid C: additional baselines, mean score over the tasks on which all listed methods share identical examples; formatting as in Table~\ref{tab:grida}. Tasks: Qwen2.5-3B, $B=256$: NQA, MFQ, Mus, PCnt, PRe; $B=1024$: NQA, MFQ, Mus. Llama-3.1-8B, both budgets: NQA, MFQ, Mus, TREC, TQA, PCnt, PRe. ReFreeKV uses $B$ as a floor and may keep more tokens.}
\label{tab:gridc}
\end{table}

\paragraph{Additional baselines.}
\method has the highest mean in three of the four settings, with margins over the best other method of 1.9 points on Qwen2.5-3B and 4.0 points on Llama-3.1-8B at $B=256$, and 0.6 points on Llama-3.1-8B at $B=1024$.
On Qwen2.5-3B at $B=1024$, which covers only three tasks, \method scores 19.0 against 19.4 for \methodfixed and 19.0 for CakeKV, so no method is clearly ahead there.
CakeKV and ReFreeKV stay within 1.0 points of SnapKV in every setting, and DefensiveKV is below SnapKV in all four, by 0.3 to 1.8 points.

\begin{table}[t]
\centering
\small
\resizebox{\columnwidth}{!}{\begin{tabular}{@{}l r c l l@{}}
\toprule
Model & $B$ & Tasks & vs.\ best baseline & vs.\ fixed $B$ \\
\midrule
Qwen2.5-3B & 128 & 6 & \textbf{$+6.8$ \scriptsize{$[+5.5, +8.0]$}} & \textbf{$+7.1$ \scriptsize{$[+5.8, +8.3]$}} \\
 & 256 & 10 & \textbf{$+6.2$ \scriptsize{$[+5.2, +7.2]$}} & \textbf{$+5.6$ \scriptsize{$[+4.7, +6.6]$}} \\
 & 512 & 6 & \textbf{$+2.2$ \scriptsize{$[+1.3, +3.2]$}} & \textbf{$+1.7$ \scriptsize{$[+0.9, +2.5]$}} \\
 & 1024 & 7 & \textbf{$+1.7$ \scriptsize{$[+0.9, +2.5]$}} & \textbf{$+1.4$ \scriptsize{$[+0.6, +2.2]$}} \\
 & 2048 & 6 & $-0.1$ \scriptsize{$[-0.7, +0.5]$} & $+0.2$ \scriptsize{$[-0.4, +0.7]$} \\
\midrule
Qwen2.5-7B & 128 & 6 & \textbf{$+4.3$ \scriptsize{$[+3.2, +5.4]$}} & \textbf{$+4.1$ \scriptsize{$[+3.1, +5.2]$}} \\
 & 256 & 5 & \textbf{$+9.2$ \scriptsize{$[+7.5, +11.0]$}} & \textbf{$+9.4$ \scriptsize{$[+7.7, +11.2]$}} \\
 & 512 & 6 & \textbf{$+1.3$ \scriptsize{$[+0.4, +2.2]$}} & \textbf{$+1.3$ \scriptsize{$[+0.4, +2.1]$}} \\
 & 1024 & 7 & \textbf{$+1.3$ \scriptsize{$[+0.5, +2.0]$}} & \textbf{$+1.1$ \scriptsize{$[+0.3, +1.8]$}} \\
 & 2048 & 6 & $+0.4$ \scriptsize{$[-0.4, +1.1]$} & $+0.2$ \scriptsize{$[-0.3, +0.8]$} \\
\midrule
Llama-3.1-8B & 256 & 8 & \textbf{$+4.0$ \scriptsize{$[+3.3, +4.8]$}} & \textbf{$+3.8$ \scriptsize{$[+3.1, +4.6]$}} \\
 & 1024 & 8 & \textbf{$+1.2$ \scriptsize{$[+0.7, +1.8]$}} & \textbf{$+0.9$ \scriptsize{$[+0.4, +1.4]$}} \\
\bottomrule
\end{tabular}
}
\caption{Difference in mean score (points) between \method and the best baseline of each setting (left) or \methodfixed (right), with 95\% paired bootstrap intervals computed from unrounded scores. Baselines exclude \methodfixed. Bold: interval entirely above zero. Settings with six tasks belong to Grid A, the others to Grid B.}
\label{tab:gains}
\end{table}

\paragraph{Statistical reliability.}
Table~\ref{tab:gains} lists the paired differences for all twelve settings.
\method is significantly better than the best baseline in ten of them; the two exceptions are at $B=2048$, where fixed budgets already approach the full cache and the differences of $-0.1$ and $+0.4$ points fall inside their intervals.

\paragraph{Gains by task.}
The largest single gains appear on TREC, a few shot classification task whose labelled examples are spread over the prompt: at $B=256$, the best baseline reaches 49.0 on Qwen2.5-3B, 46.7 on Qwen2.5-7B and 50.7 on Llama-3.1-8B, and \method 69.0, 71.5 and 66.0.
PRe behaves similarly on Qwen2.5-7B at $B=256$ (80.0 against 67.0), whereas TQA, whose answer is usually in one short passage, shows smaller gains of 0.2 to 3.7 points, and PCnt, which every method solves poorly, shows none.
The gains are therefore largest on tasks whose evidence is spread across the input.

\paragraph{Reallocating a budget versus raising it.}
PyramidKV and Ada-KV redistribute a fixed budget, across layers and across heads, using the same SnapKV scores, yet in Grid A neither improves consistently on SnapKV: Ada-KV is between 1.8 points below and 0.3 points above it, and PyramidKV is below it in all six settings, by up to 3.6 points.
At $B=128$ all three remain more than 4 points below the full cache on both models, whereas \method closes the gap by raising the total budget, at the price of the larger cache of Table~\ref{tab:effcache}.

\paragraph{Where the gain comes from.}
\methodfixed uses the token selection of Eq.~\eqref{eq:score} with a fixed budget.
In Grid A it is within 0.6 points of SnapKV in all six settings, so the disagreement and value terms add little on their own.
Adding the input dependent budget improves on \methodfixed in ten of twelve settings (Table~\ref{tab:gains}, right): by 7.1 and 4.1 points at $B=128$, by 3.8 to 9.4 points at $B=256$, and by 0.9 to 1.7 points at $B\in\{512,1024\}$.
At $B=2048$ the difference is within noise.
This comparison changes both how the cache is allocated and how much of it is kept, since \method keeps 65 to 87\% of the prompt and \methodfixed keeps $B$ tokens, and it cannot separate the two.
It shows that keeping more cache helps, not that $\lambda$ places the cache where it is needed.

\begin{table}[t]
\centering
\small
\resizebox{0.92\columnwidth}{!}{\begin{tabular}{@{}l cc cc@{}}
\toprule
 & \multicolumn{2}{c}{Qwen2.5-7B} & \multicolumn{2}{c}{Phi-3.5-mini} \\
\cmidrule(lr){2-3}\cmidrule(l){4-5}
Layers for $\bar D$ & 256 & 1024 & 256 & 1024 \\
\midrule
First third & 15.24 & 15.33 & 13.66 & 13.62 \\
Middle third & 15.32 & 15.17 & 13.61 & 13.57 \\
All layers & 15.36 & 15.25 & 13.60 & 13.65 \\
Last layer & 15.12 & 15.18 & 13.59 & 13.67 \\
\midrule
Last third (default) & 15.24 & 15.34 & 13.62 & 13.59 \\
\bottomrule
\end{tabular}
}
\caption{Effect of the layers used to compute $\bar D$ (Eq.~\ref{eq:dbar}): mean score over NQA, Qsp, HQA, 2WM and Mus, with identical examples in each column.}
\label{tab:layers}
\end{table}

\paragraph{Sensitivity to the minimum and to the layers.}
Across Grid A, the output of \method at $B=128$ is identical to its output at $B=2048$ for 90.9\% of examples on Qwen2.5-3B and 91.9\% on Qwen2.5-7B, and its mean at $B=128$ (25.9 and 18.6) is comparable to the best fixed budget method at $B=2048$ (26.2 and 18.5).
This insensitivity to $B$ follows from the large budgets of Table~\ref{tab:effcache}, in which $\Bin$ lies far above $B$ for every example.
Table~\ref{tab:layers} varies the layers in $\late$, using the first, middle or last third, all layers, or the last layer alone.
On Qwen2.5-7B and Phi-3.5-mini, at $B=256$ and $B=1024$, no variant differs from the default by more than 0.2 points and every paired interval contains zero; on Qwen2.5-7B all variants are also within 0.25 points of the full cache score of 15.15.
This is consistent with $\lambda$ varying little between inputs, and our data cannot show that late layers are better than the others.

\section{Conclusion}
\label{sec:conclusion}

The KV cache that an input needs varies widely within a task, so a fixed budget is too large for some inputs and too small for many.
\method sets the budget of each input from the dispersion of the late layer attention of its final prompt queries, between a user given minimum and the full input, without training.
In matched comparisons on three LLMs and five budgets, it improves significantly on the best fixed budget method at the same minimum in ten of twelve settings, and stays within 0.6 points of the full cache on six question answering tasks on both Qwen2.5 models.
The budgets that it assigned show that it does so by keeping 65 to 87\% of the prompt, that a fixed budget of 2{,}048 tokens comes within 0.5 points of its accuracy on both Qwen models, and that its signal varies little between inputs and is weakly negatively related to the cache that an input needs.
We therefore cannot claim that the budget is fitted to the input, and a signal that tracks the need of an input remains to be found.

\section*{Limitations}
Our evaluation covers English datasets and base models of up to 8B parameters, and we cannot guarantee that the results carry over to other languages, larger models or other tasks.
\method is compared with fixed budget methods at the same minimum budget, and because it keeps most of the prompt, a comparison at equal cache size would need fixed budgets above 2{,}048 tokens, which we did not test.
Eviction after the prompt leaves the peak memory of the prompt pass unchanged, and we measured neither latency nor throughput.
The divisor in Eq.~\eqref{eq:lambda} and the set of late layers are set by hand.

\bibliography{refs}

\clearpage
\appendix

\section{Implementation Details}
\label{app:impl}

All methods, including the baselines, run in the same code base and differ only in the block score and, for \method, in the budget.
Table~\ref{tab:impl} lists the hyperparameters of \method, of the baselines and of inference, and Table~\ref{tab:notation} the notation of Section~\ref{sec:method}.

Eviction is applied once, after the prompt has been processed and before the first token is generated; generated tokens are appended to the compressed cache without further eviction.
The maximum number of generated tokens is 128 for NQA and Qsp, 64 for MFQ and TREC, and 32 for the other tasks, and for TREC and TQA only the first generated line is scored.
A layer contributes to $\bar D$ only if its context is at least one block longer than the window and the window contains at least two queries, so that the standard deviation is defined; if no late layer qualifies, which happens only for very short prompts, $\lambda$ is set to 0.5.
The budget $\Bin$, the scalar $\lambda$ and the prompt length are logged for every example, and Tables~\ref{tab:effcache} and~\ref{tab:matched} are computed from these logs.
\ifreview\else The code, the per example scores of every run and the script that builds all tables and figures from them are available at \url{https://github.com/paultrust26/FitKV}.\fi

\begin{table}[!h]
\centering
\small
\begin{tabular}{@{}lr@{}}
\toprule
Setting & Value \\
\midrule
Block size $P$ & 16 tokens \\
Window size $w$ & 64 queries \\
Smoothing width & 5 tokens \\
Always kept & window \\
Late layers $\late$ & $\lfloor 2L/3\rfloor+1,\dots,L$ \\
Scale in Eq.~\eqref{eq:lambda} & $1/2$ \\
Value weight $\eta$ & 0.3 \\
$\varepsilon$ & $10^{-8}$ \\
\midrule
H2O initial tokens kept & 4 \\
PyramidKV smallest share & average / 20 \\
Ada-KV minimum head share & 20\% \\
\midrule
Maximum input & 16{,}384 tokens \\
Precision & 16 bit floating point \\
Decoding & greedy, batch size 1 \\
\bottomrule
\end{tabular}
\caption{Hyperparameters of \method (top), of the baselines (middle) and of inference (bottom).}
\label{tab:impl}
\end{table}

\begin{table}[!h]
\centering
\small
\begin{tabular}{@{}ll@{}}
\toprule
Symbol & Meaning \\
\midrule
$L$, $\ell$ & number of layers, layer index \\
$x$, $\mathcal{S}$ & input prompt, set of late layers \\
$H$, $h$ & key value heads per layer, head index \\
$d$ & head dimension \\
$n$, $n'$ & prompt length, context length \\
$P$, $m$, $\blk_j$ & block size, number of blocks, block $j$ \\
$\win$, $w$ & observation window, its size \\
$\bm q_t$, $\bm k_i$, $\bm v_i$ & query, key and value vectors \\
$a_{t,i}$, $\tilde a_{t,i}$ & attention of query $t$ to token $i$, smoothed \\
$A^{(\ell)}_{t,j}$ & attention of query $t$ to block $j$ \\
$\mu^{(\ell)}_j$, $\sigma^{(\ell)}_j$ & mean, std.\ of $A^{(\ell)}_{t,j}$ over $t\in\win$ \\
$\hat\mu^{(\ell)}$, $\hat\sigma^{(\ell)}$ & averages of $\mu^{(\ell)}_j$, $\sigma^{(\ell)}_j$ over blocks \\
$D_\ell$, $\bar D$ & disagreement of layer $\ell$, late layer average \\
$\varepsilon$ & constant that avoids division by zero \\
$\lambda$, $\lambda_\ell$ & budget scalar, layer weight in the score \\
$B$, $\Bin$ & minimum budget, budget of input $x$ \\
$\alpha_j$ & window mean attention to block $j$ \\
$\bm u_j$, $\bm o$ & mean value of block $j$, window mean output \\
$g^{(\ell)}_j$, $\tilde g^{(\ell)}_j$, $\eta$ & value term, rescaled value term, weight \\
$s^{(\ell)}_j$, $K$ & block score, blocks kept per layer \\
\bottomrule
\end{tabular}
\caption{Notation. Every symbol keeps this meaning throughout the paper.}
\label{tab:notation}
\end{table}

\section{Further Analysis}
\label{app:errors}

\paragraph{Remaining errors.}
\method still lowers the score of some examples, and these losses are concentrated.
At $B=128$, 12.7 to 14.0\% of the NQA, Qsp and MFQ examples score below the full cache, against at most 1.8\% on each multi document task, and the same three single document tasks account for most of the remaining loss at $B=2048$.
In 81\% of these cases SnapKV at the same budget fails as well, so the errors arise on inputs whose evidence is not retained even though \method keeps about two thirds of the prompt (Table~\ref{tab:effcache}).
For questions over a single long document, the window queries can agree on a few blocks that look relevant while the answer lies elsewhere, so agreement is a weaker indicator of sufficiency there than on multi document inputs.

\paragraph{Reallocating a budget versus adapting it.}
PyramidKV and Ada-KV redistribute a fixed budget, across layers and across heads, using the same SnapKV scores, yet in Grid A neither improves consistently on SnapKV: Ada-KV is between 1.8 points below and 0.3 points above it, and PyramidKV is below it in all six settings, by up to 3.6 points.
Redistributing a small budget cannot recover evidence that the budget is too small to hold, and at $B=128$ all three remain more than 4 points below the full cache on both models.
\method raises the total instead, and gains most at the budgets where reallocation helps least, at the price of the larger cache of Table~\ref{tab:effcache}.

\section{Accuracy by Task Category and Per Example Outcomes}
\label{app:more}

\begin{table}[!t]
\centering
\small
\resizebox{\columnwidth}{!}{\begin{tabular}{@{}l ccc ccc@{}}
\toprule
 & \multicolumn{3}{c}{Qwen2.5-3B} & \multicolumn{3}{c}{Qwen2.5-7B} \\
\cmidrule(lr){2-4}\cmidrule(l){5-7}
Method & Single & Multi & Few & Single & Multi & Few \\
\midrule
SnapKV & 59.6 & 82.1 & 75.9 & 66.0 & 87.7 & \underline{63.2} \\
PyramidKV & 52.6 & 80.0 & 73.7 & 52.2 & \underline{93.1} & 61.5 \\
Ada-KV & \underline{60.6} & \underline{83.9} & 75.8 & 57.9 & 91.7 & 62.6 \\
\midrule
\methodfixed & 59.7 & 82.6 & \underline{76.3} & \underline{67.3} & 87.7 & \underline{63.2} \\
\method & \ours{\textbf{96.8}} & \ours{\textbf{99.5}} & \ours{\textbf{100.0}} & \ours{\textbf{97.9}} & \ours{\textbf{101.5}} & \ours{\textbf{98.9}} \\
\bottomrule
\end{tabular}
}
\caption{Accuracy retained at $B=128$, in percent of the full cache score, for single document QA (NQA, Qsp, MFQ), multi document QA (HQA, 2WM, Mus) and few shot tasks (TREC and TQA; TREC only for Qwen2.5-7B). Each value is the mean over the tasks of the category divided by the full cache mean over the same tasks. Values above 100 mean that the compressed cache scored higher than the full cache.}
\label{tab:cat}
\end{table}

\paragraph{Task categories.}
Table~\ref{tab:cat} shows that at $B=128$ single document QA suffers most under fixed budgets, which retain only 52 to 67\% of full cache accuracy, while multi document QA retains 80 to 93\% and few shot tasks 62 to 76\%; \method retains between 96.8 and 101.5\% in every category on both models.
In single document tasks, where the answer to a question about a long article may lie anywhere in it, the cache an example needs varies most from one example to the next (Figure~\ref{fig:need}).
On individual tasks, SnapKV loses 17.5 points on MFQ and 13.0 points on Qsp with Qwen2.5-3B at $B=128$, whereas \method loses at most 1.7 points on any of the six question answering tasks with either model.
NQA and Mus have low scores for every method, including the full cache, partly because many NQA inputs exceed the 16{,}384 token limit and lose their question to truncation, so they contribute little to the differences.

\begin{figure*}[!t]
\centering
\includegraphics[width=\textwidth]{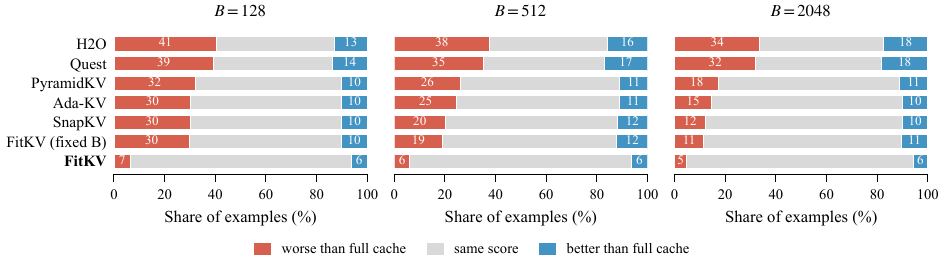}
\caption{Effect of eviction on individual examples in Grid A, pooled over Qwen2.5-3B, Qwen2.5-7B and the six question answering tasks (2{,}748 examples per budget). Each bar splits the examples into those scored lower than with the full cache (red, with percentage), the same (grey) and higher (blue, with percentage).}
\label{fig:outcomes}
\end{figure*}

\paragraph{Effect on individual examples.}
Mean scores can hide large changes that cancel out, so Figure~\ref{fig:outcomes} compares every example with its full cache score.
At $B=128$, fixed budget methods lower the score of 30 to 41\% of examples and raise it for 10 to 14\%, whereas \method lowers 6.5\% and raises 6.4\%, proportions that barely change between $B=128$ and $B=2048$.
Its distribution at $B=128$ is closer to the full cache than that of SnapKV at $B=2048$, which still lowers 12.3\% of scores.
That eviction sometimes raises a score agrees with the view that removing redundant context can sharpen attention on the evidence, but for fixed budgets the losses dominate: summed over the examples, SnapKV gains 58.9 F1 units and loses 210.5 at $B=128$.
\method gains 12.6 and loses 17.7, so its mean stays close to the full cache because it rarely changes an answer, not because gains and losses cancel.
Of the examples that SnapKV still gets wrong at $B=2048$ (168 for Qwen2.5-3B and 169 for Qwen2.5-7B), \method reproduces the full cache score on 32.1\% and 52.1\% with a sixteen times smaller minimum, but with about three times the cache of SnapKV (Table~\ref{tab:matched}).

\section{Per Task Results}
\label{app:pertask}

Each table gives the score of every method on every task for one model and one budget, and its last row gives the number of examples $N$ per task, which is the same for every method in the table.
Tables~\ref{tab:app_qwen25-3b_128} to \ref{tab:app_qwen25-7b_2048} belong to Grid A and include the full cache; at $B=128$ they also include the few shot tasks that were run on matched examples for every method, and the full cache score for TREC on Qwen2.5-7B comes from a separate full cache run on the same examples.
Tables~\ref{tab:app_qwen25-3b_256} to \ref{tab:app_llama-31-8b_1024} belong to Grid B and are restricted to the tasks on which all listed methods share examples, which is why their columns differ.
Tables~\ref{tab:app_c_qwen253b_256} to \ref{tab:app_c_llama318b_1024} give the scores of Grid C, including the additional baselines, on its tasks.
The example sets differ between the two groups (Section~\ref{sec:setup}), so scores of the same task are comparable only within one table.

\paragraph{Qwen2.5-3B, Grid A (Tables~\ref{tab:app_qwen25-3b_128} to \ref{tab:app_qwen25-3b_2048}).}
At $B=128$ the fixed budget methods lose most on Qsp and MFQ, where SnapKV scores 12.8 and 28.4 against 25.8 and 46.0 for the full cache, and on TREC, where it scores 36.3 against 60.7.
\method stays within 2 points of the full cache on all eight tasks and equals it on TREC and Mus.
NQA and Mus are low for every method including the full cache (5.6 and 6.0), so the differences on these two tasks are below one point and carry little information.
At $B=2048$ the fixed budget methods have nearly reached the full cache, and some exceed it on single tasks: Ada-KV and \methodfixed score 7.5 on Mus against 6.0 for the full cache, and Ada-KV scores 40.3 on HQA against 39.3.
\method is within 1.3 points of the full cache on every task at this budget, because it keeps most of the cache for these inputs.

\paragraph{Qwen2.5-7B, Grid A (Tables~\ref{tab:app_qwen25-7b_128} to \ref{tab:app_qwen25-7b_2048}).}
Qsp behaves differently from the other tasks.
At $B=128$ SnapKV, PyramidKV, Ada-KV and \methodfixed score between 6.6 and 7.2 against 13.8 for the full cache, whereas H2O and Quest score 9.7 and 12.6, and at $B=2048$ they reach 18.5 and 21.8, above the full cache.
On this model and task more context therefore does not help, and the full cache score should not be read as an upper bound.
The same holds for HQA at $B=512$, where SnapKV scores 34.3 against 31.5.
\method follows the full cache within 1.5 points on every task and budget, and its average differs from the full cache by at most 0.1 points at every budget.

\paragraph{Grid B (Tables~\ref{tab:app_qwen25-3b_256} to \ref{tab:app_llama-31-8b_1024}).}
The gain of \method in the averages of Table~\ref{tab:gridb} is concentrated on a few tasks.
At $B=256$ the largest differences are on TREC, where the best fixed budget method reaches 49.0, 46.7 and 50.7 on Qwen2.5-3B, Qwen2.5-7B and Llama-3.1-8B against 69.0, 71.5 and 66.0 for \method, on PRe for Qwen2.5-7B (80.0 against 67.0), and on Qsp and MFQ for Llama-3.1-8B (11.9 and 32.6 against 6.1 and 27.1).
H2O is the strongest fixed budget method on TREC at $B=256$ on all three models, although it is among the weakest on most other tasks.
PCnt is close to zero for Qwen2.5-3B (1.3 to 3.6), and on Qwen2.5-7B SnapKV, \methodfixed and \method score between 11.1 and 11.7, so this task does not separate them.
The gain on TQA is small, between 0.2 and 3.7 points at $B=256$.
At $B=1024$ the picture is more mixed.
\method is below the best fixed budget method on HQA and Mus for Qwen2.5-3B (27.1 against 28.5 and 6.0 against 6.4), on NQA for Qwen2.5-7B (6.2 against 6.5) and Llama-3.1-8B (8.6 against 9.7), and on PRe for Qwen2.5-7B (79.7 against 80.0).
Its higher averages at this budget come from TREC, Qsp and MFQ.
\method is thus not the best method on every task, and its advantage rests on tasks whose evidence is spread over the input.

\begin{table}[!t]
\centering
\small
\setlength{\tabcolsep}{3pt}
\resizebox{\ifdim\width>\columnwidth\columnwidth\else\width\fi}{!}{%
\begin{tabular}{@{}lccccccccc@{}}
\toprule
Method & NQA & Qsp & MFQ & HQA & 2WM & Mus & TREC & TQA & Avg. \\
\midrule
Full cache & \textit{5.6} & \textit{25.8} & \textit{46.0} & \textit{39.3} & \textit{35.6} & \textit{6.0} & \textit{60.7} & \textit{65.1} & \textit{35.5} \\
\midrule
H2O & 3.0 & 9.7 & 16.0 & 17.0 & 15.8 & 2.2 & 34.4 & 42.0 & 17.5 \\
Quest & 2.4 & 10.7 & 19.5 & 18.8 & 16.1 & 1.9 & 33.8 & 48.0 & 18.9 \\
SnapKV & 4.8 & 12.8 & 28.4 & 31.5 & 30.3 & 4.7 & 36.3 & 59.1 & 26.0 \\
PyramidKV & 4.3 & 10.8 & 25.6 & 29.5 & 30.4 & 4.8 & 35.7 & 57.0 & 24.8 \\
Ada-KV & 4.9 & 12.8 & 29.2 & 32.2 & 30.7 & 5.0 & 36.0 & 59.3 & 26.2 \\
\methodfixed & 5.3 & 12.9 & 28.0 & 31.6 & 30.6 & 4.6 & 36.3 & 59.6 & 26.1 \\
\method & 5.8 & 24.1 & 44.9 & 39.4 & 35.1 & 6.0 & 60.7 & 65.0 & 35.1 \\
\midrule
$N$ & 200 & 224 & 150 & 300 & 300 & 200 & 300 & 300 & \\
\bottomrule
\end{tabular}}
\caption{Per task scores, Qwen2.5-3B, $B=128$. All rows use identical examples; Avg. is the mean over the tasks shown and $N$ is the number of examples per task.}
\label{tab:app_qwen25-3b_128}
\end{table}

\begin{table}[!t]
\centering
\small
\setlength{\tabcolsep}{3pt}
\resizebox{\ifdim\width>\columnwidth\columnwidth\else\width\fi}{!}{%
\begin{tabular}{@{}lccccccc@{}}
\toprule
Method & NQA & Qsp & MFQ & HQA & 2WM & Mus & Avg. \\
\midrule
Full cache & \textit{5.6} & \textit{25.8} & \textit{46.0} & \textit{39.3} & \textit{35.6} & \textit{6.0} & \textit{26.4} \\
\midrule
H2O & 3.6 & 13.5 & 20.3 & 21.4 & 20.6 & 3.2 & 13.8 \\
Quest & 3.2 & 15.6 & 24.1 & 20.8 & 20.1 & 3.0 & 14.5 \\
SnapKV & 5.9 & 18.9 & 42.2 & 37.0 & 32.3 & 5.5 & 23.6 \\
PyramidKV & 5.4 & 15.4 & 32.0 & 31.4 & 31.1 & 4.6 & 20.0 \\
Ada-KV & 4.5 & 17.3 & 40.5 & 35.7 & 31.3 & 4.6 & 22.3 \\
\methodfixed & 6.5 & 21.3 & 42.3 & 37.6 & 31.9 & 5.5 & 24.2 \\
\method & 5.8 & 24.1 & 44.7 & 39.2 & 35.4 & 6.0 & 25.9 \\
\midrule
$N$ & 200 & 224 & 150 & 300 & 300 & 200 & \\
\bottomrule
\end{tabular}}
\caption{Per task scores, Qwen2.5-3B, $B=512$. All rows use identical examples; Avg. is the mean over the tasks shown and $N$ is the number of examples per task.}
\label{tab:app_qwen25-3b_512}
\end{table}

\begin{table}[!t]
\centering
\small
\setlength{\tabcolsep}{3pt}
\resizebox{\ifdim\width>\columnwidth\columnwidth\else\width\fi}{!}{%
\begin{tabular}{@{}lccccccc@{}}
\toprule
Method & NQA & Qsp & MFQ & HQA & 2WM & Mus & Avg. \\
\midrule
Full cache & \textit{5.6} & \textit{25.8} & \textit{46.0} & \textit{39.3} & \textit{35.6} & \textit{6.0} & \textit{26.4} \\
\midrule
H2O & 4.0 & 18.7 & 25.4 & 21.9 & 21.6 & 3.7 & 15.9 \\
Quest & 4.0 & 20.3 & 27.1 & 21.9 & 21.9 & 4.2 & 16.6 \\
SnapKV & 6.1 & 23.6 & 45.0 & 40.0 & 35.3 & 7.2 & 26.2 \\
PyramidKV & 5.3 & 20.2 & 40.1 & 38.5 & 33.5 & 6.7 & 24.0 \\
Ada-KV & 4.6 & 22.4 & 45.1 & 40.3 & 35.8 & 7.5 & 26.0 \\
\methodfixed & 5.7 & 22.9 & 44.4 & 40.2 & 34.8 & 7.5 & 25.9 \\
\method & 5.7 & 24.5 & 45.7 & 39.4 & 35.2 & 6.0 & 26.1 \\
\midrule
$N$ & 200 & 224 & 150 & 300 & 300 & 200 & \\
\bottomrule
\end{tabular}}
\caption{Per task scores, Qwen2.5-3B, $B=2048$. All rows use identical examples; Avg. is the mean over the tasks shown and $N$ is the number of examples per task.}
\label{tab:app_qwen25-3b_2048}
\end{table}

\begin{table}[!t]
\centering
\small
\setlength{\tabcolsep}{3pt}
\resizebox{\ifdim\width>\columnwidth\columnwidth\else\width\fi}{!}{%
\begin{tabular}{@{}lcccccccc@{}}
\toprule
Method & NQA & Qsp & MFQ & HQA & 2WM & Mus & TREC & Avg. \\
\midrule
Full cache & \textit{6.1} & \textit{13.8} & \textit{36.1} & \textit{31.5} & \textit{18.7} & \textit{5.6} & \textit{60.7} & \textit{24.6} \\
\midrule
H2O & 3.3 & 9.7 & 16.3 & 17.6 & 13.1 & 3.5 & 36.0 & 14.2 \\
Quest & 3.6 & 12.6 & 20.8 & 20.0 & 14.1 & 2.4 & 35.3 & 15.6 \\
SnapKV & 5.3 & 7.2 & 24.5 & 28.1 & 16.9 & 3.9 & 38.3 & 17.8 \\
PyramidKV & 5.3 & 6.6 & 17.4 & 29.4 & 18.6 & 4.1 & 37.3 & 16.9 \\
Ada-KV & 5.5 & 7.1 & 19.9 & 29.3 & 16.8 & 5.1 & 38.0 & 17.4 \\
\methodfixed & 5.5 & 7.1 & 25.1 & 28.6 & 16.4 & 3.9 & 38.3 & 17.9 \\
\method & 6.1 & 13.9 & 34.8 & 31.6 & 19.4 & 5.7 & 60.0 & 24.5 \\
\midrule
$N$ & 200 & 224 & 150 & 300 & 300 & 200 & 300 & \\
\bottomrule
\end{tabular}}
\caption{Per task scores, Qwen2.5-7B, $B=128$. All rows use identical examples; Avg. is the mean over the tasks shown and $N$ is the number of examples per task.}
\label{tab:app_qwen25-7b_128}
\end{table}

\begin{table}[!t]
\centering
\small
\setlength{\tabcolsep}{3pt}
\resizebox{\ifdim\width>\columnwidth\columnwidth\else\width\fi}{!}{%
\begin{tabular}{@{}lccccccc@{}}
\toprule
Method & NQA & Qsp & MFQ & HQA & 2WM & Mus & Avg. \\
\midrule
Full cache & \textit{6.1} & \textit{13.8} & \textit{36.1} & \textit{31.5} & \textit{18.7} & \textit{5.6} & \textit{18.6} \\
\midrule
H2O & 4.0 & 14.3 & 21.2 & 17.8 & 12.9 & 2.9 & 12.2 \\
Quest & 4.4 & 17.3 & 25.5 & 22.3 & 14.5 & 2.6 & 14.4 \\
SnapKV & 5.4 & 10.6 & 33.5 & 34.3 & 15.9 & 4.0 & 17.3 \\
PyramidKV & 5.4 & 8.6 & 29.7 & 30.6 & 15.8 & 4.8 & 15.8 \\
Ada-KV & 6.0 & 8.4 & 26.6 & 30.6 & 17.1 & 4.3 & 15.5 \\
\methodfixed & 5.6 & 10.7 & 33.2 & 34.1 & 15.9 & 4.5 & 17.3 \\
\method & 6.2 & 13.7 & 35.1 & 31.6 & 19.3 & 5.7 & 18.6 \\
\midrule
$N$ & 200 & 224 & 150 & 300 & 300 & 200 & \\
\bottomrule
\end{tabular}}
\caption{Per task scores, Qwen2.5-7B, $B=512$. All rows use identical examples; Avg. is the mean over the tasks shown and $N$ is the number of examples per task.}
\label{tab:app_qwen25-7b_512}
\end{table}

\begin{table}[!t]
\centering
\small
\setlength{\tabcolsep}{3pt}
\resizebox{\ifdim\width>\columnwidth\columnwidth\else\width\fi}{!}{%
\begin{tabular}{@{}lccccccc@{}}
\toprule
Method & NQA & Qsp & MFQ & HQA & 2WM & Mus & Avg. \\
\midrule
Full cache & \textit{6.1} & \textit{13.8} & \textit{36.1} & \textit{31.5} & \textit{18.7} & \textit{5.6} & \textit{18.6} \\
\midrule
H2O & 4.5 & 18.5 & 24.5 & 20.8 & 14.4 & 3.1 & 14.3 \\
Quest & 4.3 & 21.8 & 28.1 & 21.7 & 16.4 & 3.3 & 15.9 \\
SnapKV & 5.2 & 12.8 & 34.6 & 32.6 & 18.3 & 5.0 & 18.1 \\
PyramidKV & 5.4 & 12.0 & 35.8 & 33.3 & 17.2 & 4.5 & 18.0 \\
Ada-KV & 6.1 & 12.4 & 34.9 & 34.1 & 18.4 & 4.4 & 18.4 \\
\methodfixed & 5.5 & 13.4 & 36.1 & 32.6 & 18.5 & 5.0 & 18.5 \\
\method & 6.2 & 13.6 & 36.2 & 31.4 & 19.3 & 5.7 & 18.7 \\
\midrule
$N$ & 200 & 224 & 150 & 300 & 300 & 200 & \\
\bottomrule
\end{tabular}}
\caption{Per task scores, Qwen2.5-7B, $B=2048$. All rows use identical examples; Avg. is the mean over the tasks shown and $N$ is the number of examples per task.}
\label{tab:app_qwen25-7b_2048}
\end{table}

\begin{table}[!t]
\centering
\small
\setlength{\tabcolsep}{3pt}
\resizebox{\ifdim\width>\columnwidth\columnwidth\else\width\fi}{!}{%
\begin{tabular}{@{}lccccccccccc@{}}
\toprule
Method & NQA & Qsp & MFQ & HQA & 2WM & Mus & TREC & TQA & PCnt & PRe & Avg. \\
\midrule
H2O & 3.7 & 11.0 & 17.7 & 12.9 & 18.6 & 2.0 & 49.0 & 37.0 & 1.3 & 7.0 & 16.0 \\
Quest & 3.5 & 13.7 & 22.5 & 13.8 & 21.0 & 2.2 & 44.0 & 43.0 & 3.6 & 11.5 & 17.9 \\
SnapKV & 5.4 & 15.8 & 34.6 & 25.2 & 27.0 & 4.7 & 42.0 & 54.5 & 2.8 & 14.0 & 22.6 \\
\methodfixed & 5.5 & 17.7 & 38.1 & 25.5 & 28.2 & 4.8 & 40.5 & 54.5 & 2.7 & 14.0 & 23.1 \\
\method & 5.9 & 26.2 & 44.8 & 27.1 & 32.4 & 6.0 & 69.0 & 58.2 & 2.7 & 15.3 & 28.8 \\
\midrule
$N$ & 200 & 200 & 150 & 200 & 200 & 200 & 200 & 200 & 300 & 300 & \\
\bottomrule
\end{tabular}}
\caption{Per task scores, Qwen2.5-3B, $B=256$, on the tasks where all methods share identical examples; Avg. is the mean over the tasks shown and $N$ is the number of examples per task.}
\label{tab:app_qwen25-3b_256}
\end{table}

\begin{table}[!t]
\centering
\small
\setlength{\tabcolsep}{3pt}
\resizebox{\ifdim\width>\columnwidth\columnwidth\else\width\fi}{!}{%
\begin{tabular}{@{}lcccccccc@{}}
\toprule
Method & Qsp & MFQ & HQA & 2WM & Mus & TREC & TQA & Avg. \\
\midrule
H2O & 16.3 & 22.0 & 15.0 & 20.5 & 3.3 & 58.3 & 40.5 & 25.1 \\
Quest & 17.8 & 26.0 & 14.5 & 20.7 & 4.0 & 55.2 & 47.1 & 26.5 \\
SnapKV & 24.0 & 43.0 & 28.4 & 30.5 & 6.2 & 62.5 & 58.2 & 36.1 \\
\methodfixed & 23.8 & 44.4 & 28.5 & 30.9 & 6.4 & 62.0 & 58.5 & 36.4 \\
\method & 25.9 & 45.3 & 27.1 & 32.9 & 6.0 & 69.0 & 58.2 & 37.8 \\
\midrule
$N$ & 200 & 150 & 200 & 200 & 200 & 200 & 200 & \\
\bottomrule
\end{tabular}}
\caption{Per task scores, Qwen2.5-3B, $B=1024$, on the tasks where all methods share identical examples; Avg. is the mean over the tasks shown and $N$ is the number of examples per task.}
\label{tab:app_qwen25-3b_1024}
\end{table}

\begin{table}[!t]
\centering
\small
\setlength{\tabcolsep}{3pt}
\resizebox{\ifdim\width>\columnwidth\columnwidth\else\width\fi}{!}{%
\begin{tabular}{@{}lcccccc@{}}
\toprule
Method & MFQ & TREC & TQA & PCnt & PRe & Avg. \\
\midrule
H2O & 18.2 & 46.7 & 35.9 & 5.3 & 15.3 & 24.3 \\
Quest & 24.5 & 41.9 & 45.8 & 6.7 & 31.6 & 30.1 \\
SnapKV & 32.1 & 45.5 & 56.3 & 11.1 & 65.7 & 42.1 \\
\methodfixed & 31.5 & 44.0 & 56.3 & 11.1 & 67.0 & 42.0 \\
\method & 34.9 & 71.5 & 59.1 & 11.3 & 80.0 & 51.4 \\
\midrule
$N$ & 150 & 200 & 200 & 300 & 300 & \\
\bottomrule
\end{tabular}}
\caption{Per task scores, Qwen2.5-7B, $B=256$, on the tasks where all methods share identical examples; Avg. is the mean over the tasks shown and $N$ is the number of examples per task.}
\label{tab:app_qwen25-7b_256}
\end{table}

\begin{table}[!t]
\centering
\small
\setlength{\tabcolsep}{3pt}
\resizebox{\ifdim\width>\columnwidth\columnwidth\else\width\fi}{!}{%
\begin{tabular}{@{}lcccccccc@{}}
\toprule
Method & NQA & MFQ & Mus & TREC & TQA & PCnt & PRe & Avg. \\
\midrule
H2O & 3.5 & 21.1 & 2.7 & 59.0 & 51.9 & 6.3 & 21.4 & 23.7 \\
Quest & 4.6 & 28.7 & 3.4 & 60.2 & 56.2 & 5.5 & 35.7 & 27.8 \\
SnapKV & 6.5 & 35.3 & 4.2 & 64.5 & 67.0 & 11.7 & 79.3 & 38.4 \\
\methodfixed & 6.3 & 36.1 & 4.4 & 64.5 & 66.7 & 11.7 & 80.0 & 38.5 \\
\method & 6.2 & 36.1 & 5.7 & 71.5 & 66.5 & 11.7 & 79.7 & 39.6 \\
\midrule
$N$ & 200 & 150 & 200 & 200 & 300 & 300 & 300 & \\
\bottomrule
\end{tabular}}
\caption{Per task scores, Qwen2.5-7B, $B=1024$, on the tasks where all methods share identical examples; Avg. is the mean over the tasks shown and $N$ is the number of examples per task.}
\label{tab:app_qwen25-7b_1024}
\end{table}

\begin{table}[!t]
\centering
\small
\setlength{\tabcolsep}{3pt}
\resizebox{\ifdim\width>\columnwidth\columnwidth\else\width\fi}{!}{%
\begin{tabular}{@{}lccccccccc@{}}
\toprule
Method & NQA & Qsp & MFQ & HQA & 2WM & Mus & TREC & TQA & Avg. \\
\midrule
H2O & 2.6 & 5.7 & 16.1 & 10.6 & 11.2 & 6.9 & 50.7 & 58.1 & 20.2 \\
Quest & 3.9 & 5.5 & 15.5 & 9.8 & 10.6 & 6.8 & 48.2 & 60.3 & 20.1 \\
SnapKV & 7.3 & 6.1 & 26.4 & 11.3 & 14.2 & 6.5 & 49.5 & 74.9 & 24.5 \\
\methodfixed & 8.0 & 5.9 & 27.1 & 11.3 & 14.3 & 6.6 & 49.8 & 74.9 & 24.7 \\
\method & 8.6 & 11.9 & 32.6 & 11.8 & 14.0 & 8.5 & 66.0 & 75.1 & 28.6 \\
\midrule
$N$ & 200 & 200 & 150 & 200 & 200 & 200 & 300 & 300 & \\
\bottomrule
\end{tabular}}
\caption{Per task scores, Llama-3.1-8B, $B=256$, on the tasks where all methods share identical examples; Avg. is the mean over the tasks shown and $N$ is the number of examples per task.}
\label{tab:app_llama-31-8b_256}
\end{table}

\begin{table}[!t]
\centering
\small
\setlength{\tabcolsep}{3pt}
\resizebox{\ifdim\width>\columnwidth\columnwidth\else\width\fi}{!}{%
\begin{tabular}{@{}lccccccccc@{}}
\toprule
Method & NQA & Qsp & MFQ & HQA & 2WM & Mus & TREC & TQA & Avg. \\
\midrule
H2O & 2.8 & 6.9 & 19.4 & 11.0 & 12.2 & 7.0 & 60.0 & 60.0 & 22.4 \\
Quest & 4.5 & 7.3 & 19.3 & 9.7 & 10.8 & 7.7 & 57.6 & 59.4 & 22.0 \\
SnapKV & 9.7 & 9.4 & 29.3 & 11.9 & 13.8 & 7.4 & 62.7 & 74.7 & 27.4 \\
\methodfixed & 9.5 & 9.0 & 31.3 & 11.8 & 13.6 & 7.4 & 63.7 & 74.7 & 27.6 \\
\method & 8.6 & 12.1 & 32.3 & 11.8 & 14.0 & 8.7 & 66.0 & 75.0 & 28.6 \\
\midrule
$N$ & 200 & 200 & 150 & 200 & 200 & 200 & 300 & 300 & \\
\bottomrule
\end{tabular}}
\caption{Per task scores, Llama-3.1-8B, $B=1024$, on the tasks where all methods share identical examples; Avg. is the mean over the tasks shown and $N$ is the number of examples per task.}
\label{tab:app_llama-31-8b_1024}
\end{table}

\begin{table}[!t]
\centering
\small
\setlength{\tabcolsep}{3pt}
\resizebox{\ifdim\width>\columnwidth\columnwidth\else\width\fi}{!}{%
\begin{tabular}{@{}lcccccc@{}}
\toprule
Method & NQA & MFQ & Mus & PCnt & PRe & Avg. \\
\midrule
H2O & 3.7 & 17.7 & 2.0 & 1.3 & 7.0 & 6.3 \\
Quest & 3.5 & 22.5 & 2.2 & 3.6 & 11.5 & 8.7 \\
SnapKV & 5.4 & 34.6 & 4.7 & 2.8 & 14.0 & 12.3 \\
CakeKV & 5.7 & 37.6 & 5.0 & 2.7 & 14.0 & 13.0 \\
DefensiveKV & 5.4 & 30.5 & 4.7 & 2.7 & 13.7 & 11.4 \\
ReFreeKV & 5.5 & 34.8 & 4.7 & 2.8 & 13.7 & 12.3 \\
\methodfixed & 5.5 & 38.1 & 4.8 & 2.7 & 14.0 & 13.0 \\
\method & 5.9 & 44.8 & 6.0 & 2.7 & 15.3 & 14.9 \\
\midrule
$N$ & 200 & 150 & 200 & 300 & 300 & \\
\bottomrule
\end{tabular}}
\caption{Per task scores, Qwen2.5-3B, $B=256$, for the methods of Grid C, on the tasks where all methods share identical examples. Avg. is the mean over the tasks shown and $N$ is the number of examples per task.}
\label{tab:app_c_qwen253b_256}
\end{table}

\begin{table}[!t]
\centering
\small
\setlength{\tabcolsep}{3pt}
\resizebox{\ifdim\width>\columnwidth\columnwidth\else\width\fi}{!}{%
\begin{tabular}{@{}lcccc@{}}
\toprule
Method & NQA & MFQ & Mus & Avg. \\
\midrule
H2O & 3.8 & 22.0 & 3.3 & 9.7 \\
Quest & 3.5 & 26.0 & 4.0 & 11.2 \\
SnapKV & 6.4 & 43.0 & 6.2 & 18.5 \\
CakeKV & 6.1 & 44.3 & 6.6 & 19.0 \\
DefensiveKV & 4.8 & 40.6 & 4.6 & 16.7 \\
ReFreeKV & 6.1 & 43.4 & 6.2 & 18.6 \\
\methodfixed & 7.4 & 44.4 & 6.4 & 19.4 \\
\method & 5.8 & 45.3 & 6.0 & 19.0 \\
\midrule
$N$ & 200 & 150 & 200 & \\
\bottomrule
\end{tabular}}
\caption{Per task scores, Qwen2.5-3B, $B=1024$, for the methods of Grid C, on the tasks where all methods share identical examples. Avg. is the mean over the tasks shown and $N$ is the number of examples per task.}
\label{tab:app_c_qwen253b_1024}
\end{table}

\begin{table}[!t]
\centering
\small
\setlength{\tabcolsep}{3pt}
\resizebox{\ifdim\width>\columnwidth\columnwidth\else\width\fi}{!}{%
\begin{tabular}{@{}lcccccccc@{}}
\toprule
Method & NQA & MFQ & Mus & TREC & TQA & PCnt & PRe & Avg. \\
\midrule
H2O & 2.6 & 16.1 & 6.9 & 50.7 & 58.1 & 4.7 & 37.0 & 25.2 \\
Quest & 3.9 & 15.5 & 6.8 & 48.2 & 60.3 & 5.2 & 37.7 & 25.4 \\
SnapKV & 7.3 & 26.4 & 6.5 & 49.5 & 74.9 & 4.4 & 41.3 & 30.1 \\
CakeKV & 7.1 & 26.8 & 6.3 & 43.3 & 75.3 & 4.6 & 41.0 & 29.2 \\
DefensiveKV & 6.6 & 23.8 & 6.5 & 51.3 & 75.1 & 4.5 & 41.0 & 29.8 \\
ReFreeKV & 7.3 & 27.0 & 6.4 & 49.5 & 74.9 & 4.4 & 41.3 & 30.1 \\
\methodfixed & 8.0 & 27.1 & 6.6 & 49.8 & 74.9 & 4.4 & 41.3 & 30.3 \\
\method & 8.6 & 32.6 & 8.5 & 66.0 & 75.1 & 4.7 & 44.2 & 34.3 \\
\midrule
$N$ & 200 & 150 & 200 & 300 & 300 & 300 & 300 & \\
\bottomrule
\end{tabular}}
\caption{Per task scores, Llama-3.1-8B, $B=256$, for the methods of Grid C, on the tasks where all methods share identical examples. Avg. is the mean over the tasks shown and $N$ is the number of examples per task.}
\label{tab:app_c_llama318b_256}
\end{table}

\begin{table}[!t]
\centering
\small
\setlength{\tabcolsep}{3pt}
\resizebox{\ifdim\width>\columnwidth\columnwidth\else\width\fi}{!}{%
\begin{tabular}{@{}lcccccccc@{}}
\toprule
Method & NQA & MFQ & Mus & TREC & TQA & PCnt & PRe & Avg. \\
\midrule
H2O & 2.8 & 19.4 & 7.0 & 60.0 & 60.0 & 4.9 & 36.7 & 27.3 \\
Quest & 4.5 & 19.3 & 7.7 & 57.6 & 59.4 & 5.0 & 38.7 & 27.5 \\
SnapKV & 9.7 & 29.3 & 7.4 & 62.7 & 74.7 & 4.6 & 43.1 & 33.1 \\
CakeKV & 10.1 & 30.2 & 7.4 & 61.3 & 74.8 & 4.5 & 42.7 & 33.0 \\
DefensiveKV & 6.9 & 28.7 & 6.3 & 62.0 & 74.8 & 4.4 & 41.6 & 32.1 \\
ReFreeKV & 9.5 & 29.6 & 7.4 & 63.0 & 74.8 & 4.5 & 43.5 & 33.2 \\
\methodfixed & 9.5 & 31.3 & 7.4 & 63.7 & 74.7 & 4.6 & 43.8 & 33.6 \\
\method & 8.6 & 32.3 & 8.7 & 66.0 & 75.0 & 4.7 & 44.2 & 34.2 \\
\midrule
$N$ & 200 & 150 & 200 & 300 & 300 & 300 & 300 & \\
\bottomrule
\end{tabular}}
\caption{Per task scores, Llama-3.1-8B, $B=1024$, for the methods of Grid C, on the tasks where all methods share identical examples. Avg. is the mean over the tasks shown and $N$ is the number of examples per task.}
\label{tab:app_c_llama318b_1024}
\end{table}

\end{document}